\documentclass[10pt,twocolumn,letterpaper]{article}

\usepackage[pagenumbers]{cvpr}
\usepackage{booktabs}
\usepackage{multirow}
\usepackage{amssymb}
\usepackage{siunitx}
\usepackage{diagbox}
\usepackage{bbding}
\usepackage{graphicx}

\usepackage{stfloats}

\definecolor{linkblue}{rgb}{0.21,0.49,0.74}
\usepackage[breaklinks,colorlinks,allcolors=linkblue]{hyperref}

\hypersetup{pdftitle={From the Inside Out: Realistic Finger Vein Generation via 3D Identity Modeling},pdfauthor={Yifan Wang, Jie Gui, Changsheng Chen, Adams Wai-Kin Kong, Ju Jia, Xin Gong, Alex Kot}}

\title{From the Inside Out: Realistic Finger Vein Generation via 3D Identity Modeling}

\author{
Yifan Wang$^{1}$\enspace Jie Gui$^{1\dagger}$\enspace Changsheng Chen$^{2}$\enspace Adams Wai-Kin Kong$^{3}$\enspace Ju Jia$^{1}$\enspace Xin Gong$^{1}$\enspace Alex Kot$^{2,3,4}$\\
{\normalsize $^{1}$Southeast University\quad $^{2}$Shenzhen MSU-BIT University\quad $^{3}$Nanyang Technological University\quad $^{4}$VinUniversity}\\
{\normalsize\texttt{230239767@seu.edu.cn}\quad\texttt{guijie@seu.edu.cn}}
}

\makeatletter
\g@addto@macro\@maketitle{%
	\vspace{-8pt}
	\begin{minipage}{\textwidth}
		\centering
		\captionsetup{hypcap=false}
		\includegraphics[width=\textwidth]{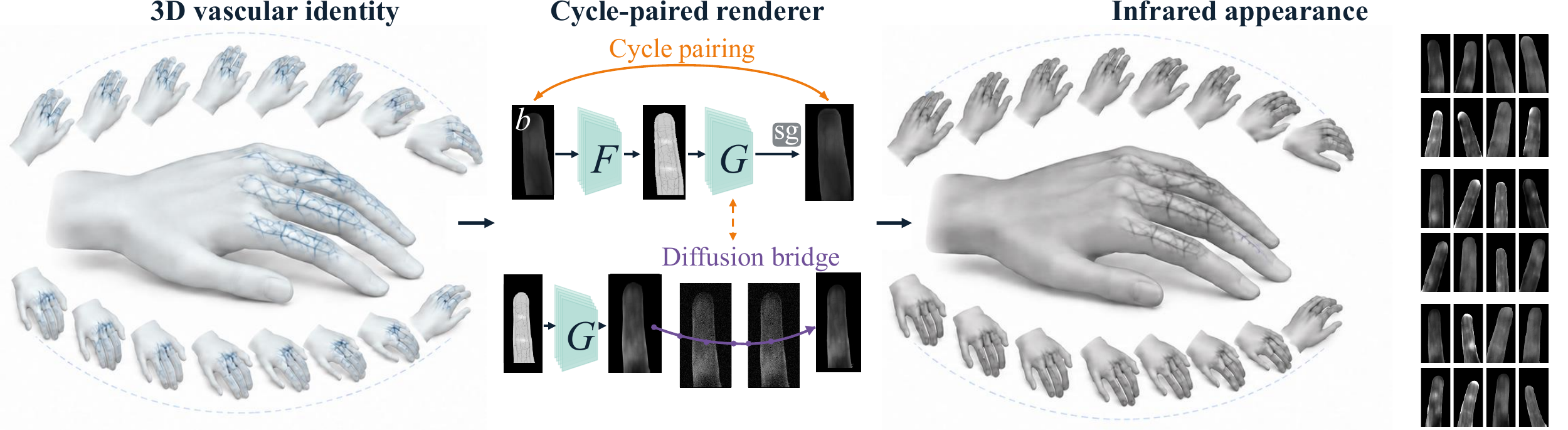}
\captionof{figure}{
	Overview of VeinPose3D.
	An articulated hand and its embedded finger veins jointly
	define a 3D identity, from which controllable acquisition
	poses produce structural observations.
	CycleBridge converts these observations into realistic
	near-infrared images.
	The six output rows show the index, middle, and ring
	fingers, with two rows per finger.
}
		\label{fig:concept}
	\end{minipage}
	\vspace{5pt}
}
\makeatother

\begin{document}

\maketitle

\begin{abstract}

	Synthetic data offers a scalable solution to the shortage of training data for finger vein recognition. However, generating realistic images that preserve a shared identity across acquisition poses remains challenging. We introduce VeinPose3D, a framework that synthesizes near-infrared finger vein images through explicit 3D identity modeling and simulated acquisition. VeinPose3D jointly defines identity through an articulated hand and its embedded veins, generating vascular networks within finger tissue under anatomical constraints. Tissue and vessels deform together as the hand changes pose, enabling independent control over identity and acquisition pose. To learn realistic infrared appearance, we propose CycleBridge, which pairs cycle-reconstructed real images with their original observations for diffusion training. This allows synthetic identities to benefit from real appearance supervision without corresponding real acquisitions. Pre-training a recognizer on 3,000 synthetic identities with 100 images per identity, followed by real-data fine-tuning, achieves an average TAR@FAR=$10^{-6}$ of 92.97\%
	across four real datasets, exceeding real-only training by 22.21\%. Experimental results demonstrate that 3D identity modeling and simulated acquisition with VeinPose3D provide effective synthetic training data for finger vein recognition.

\end{abstract}
\section{Introduction}
\label{sec:intro}

Finger vein recognition uses subcutaneous vascular patterns for authentication~\cite{zhang2014similarity} and has attracted considerable interest for its security and stability~\cite{wang2026deep}. However, progress is limited by the shortage of large-scale, diverse training data~\cite{wang2025fingerveinsyn}. Effective training sets must capture both subtle structural differences across fingers and appearance variations of the same finger under different poses and imaging conditions~\cite{wang2025fingerveinsyn}. The former requires recruiting more subjects, while the latter requires repeated acquisitions. Both increase collection costs and face restrictions on consent and biometric data sharing~\cite{boutros2023idiffface}. Synthetic data offers a scalable alternative by generating new identities with diverse observations, expanding training coverage while reducing the need for additional data collection~\cite{qiu2021synface,kim2023dcface}.

However, more synthetic samples do not necessarily provide better supervision for recognition. Samples of the same identity must capture acquisition variations while preserving identity consistency~\cite{kim2023dcface,boutros2023idiffface,xu2024id3}. For finger veins, this raises a specific question: how should the observed vein pattern change when the same finger is imaged in a different pose.

The vein pattern in an image is a two-dimensional observation
of vessels embedded in tissue under specific imaging
conditions~\cite{shang2026lsappv,huang2025fullview}.
Finger flexion and rotation change the spatial relationship
of the tissue and vessels to the viewing direction, affecting
vessel projections and visibility.
A single 2D pattern does not specify these relationships~\cite{huang2026reconstruction}.
Modeling acquisition variations within an identity therefore
requires describing both the spatial distribution of veins
within the tissue and their coupled deformation during
articulation.
Tissue geometry must consequently be included in the
identity representation to provide a consistent 3D structure
for observations across poses.

A 3D identity specifies tissue geometry and vascular
structure, while realistic near-infrared appearance must
be learned from real observations. Unpaired methods such
as CycleGAN~\cite{zhu2017cyclegan} can map synthetic
structures to the real image domain, but capturing the
infrared appearance of vessels and tissue remains
challenging with limited training data. Even when identity
structure and appearance generation are decoupled,
appearance learning remains constrained by the coverage
of real samples~\cite{ou2022gan,wang2026fveinsyn}.
Diffusion models offer a way to improve appearance realism
through progressive refinement~\cite{saharia2022palette},
but unpaired distribution matching alone does not ensure
that vessel locations and connectivity are preserved.
Visually realistic outputs may therefore deviate from the
specified identity. Conditioning diffusion on vascular
structure provides more explicit structural
control~\cite{zhang2023controlnet}. However, the lack of
sample-level correspondence between synthetic vascular
structures and real infrared observations prevents direct
paired supervision for these conditional diffusion
models~\cite{li2023bbdm,liu2023i2sb}.

To address these challenges, we propose VeinPose3D,
a finger vein synthesis framework based on explicit
3D identity modeling and controllable acquisition simulation.
We define each identity through articulated hand geometry
and embedded veins, with vessel distributions and
connectivity constrained by regional anatomy.
Controllable articulation and viewpoint generate different
structural observations of the same identity.
We further propose CycleBridge, an image-to-image
diffusion model that pairs cycle-reconstructed real images
with their original observations for training.
A shared mapping provides image conditions during both
training and synthesis, enabling realistic appearance
generation for new 3D identities without corresponding
real acquisitions.

Experiments demonstrate the effectiveness of VeinPose3D
for finger vein recognition, cross-dataset generalization,
and recognition under longitudinal finger rotation.
Ablation studies examine the roles of 3D identity modeling,
regional constraints, and diffusion refinement.
Our main contributions are as follows:
\begin{itemize}
	\item We propose \textbf{VeinPose3D}, a finger vein
	synthesis framework that generates realistic near-infrared
	images through explicit 3D identity modeling and
	controllable acquisition simulation, with independent
	control over identity and acquisition pose.
	
	\item We propose a 3D venous identity model grounded
	in anatomical constraints.
	Tissue geometry, joint locations, and regional venous
	connectivity guide network generation, jointly defining
	identity through hand anatomy and embedded veins.
	
	\item We propose \textbf{CycleBridge}, an image-to-image
	diffusion model trained on cycle reconstructions paired
	with their original real images.
	A shared mapping connects training and synthesis,
	enabling appearance learning for new identities without
	paired synthetic--real acquisitions.
\end{itemize}

\begin{figure*}[t]
	\centering
	\includegraphics[width=\textwidth]{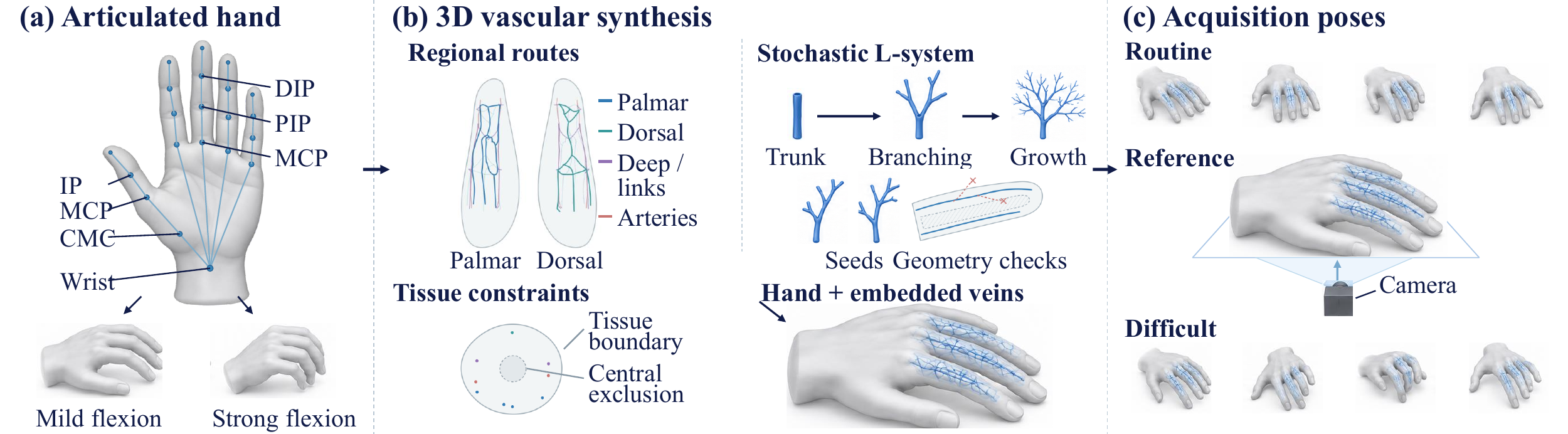}
\caption{
	3D identity modeling and controllable acquisition in
	VeinPose3D.
	(a) An articulated hand provides joint-level control
	over acquisition pose.
	(b) Regional vascular organization, tissue constraints,
	and stochastic branching define embedded vascular
	networks; hand geometry and embedded veins jointly
	constitute an identity.
	(c) The identity is observed under a reference pose,
	routine variations, and challenging configurations
	from a camera below the hand.
}
	\label{fig:venous_identity}
\end{figure*}

\section{Related Work}
\label{sec:related_work}

\subsection{Synthetic Data for Biometric Recognition}

Synthetic biometric data must preserve identity while
capturing realistic intra-class variation. Face synthesis
addresses this through identity-conditioned diffusion
models~\cite{kim2023dcface,boutros2023idiffface,mi2025morphface} or
3D rendering with controllable appearance
factors~\cite{bae2023digiface}. Fingerprint generators
similarly produce multiple impressions per synthetic
identity and control acquisition-related
appearance~\cite{engelsma2023printsgan,grosz2025universal}.
In palmprint synthesis, explicit crease models provide
identity structure, while learned mappings generate
realistic pattern~\cite{zhao2022bezierpalm,shen2023rpgpalm,
	jin2024pcepalm,pranjal2019palmprint}. Recent diffusion approaches further
control intra-class variation and non-rigid
deformation~\cite{jin2025diffpalm,zou2026flowpalm}.
These studies establish the importance of identity
consistency and acquisition diversity across biometric
modalities. For finger veins, acquisition variation also
depends on the spatial relationship between vessels and
surrounding tissue. Our method explicitly defines this
relationship within an articulated 3D hand, allowing
controllable acquisition poses to change vessel geometry
and projection while retaining the same vascular identity.
\subsection{Vein Image Synthesis}

Existing methods expand vascular identity coverage through
analytical modeling, pattern recombination, and adversarial
generation~\cite{hillerstrom2014generating,ou2022gan}.
FVeinSyn combines anatomically constrained stochastic
L-systems, region-aware generation, and geometric and optical
perturbations to diversify samples~\cite{wang2026fveinsyn}.
However, variations derived from 2D vascular patterns lack
tissue--vessel spatial relationships, limiting their ability
to jointly capture changes in finger contours, vessel positions,
and imaging depth under rotation and flexion.

3D approaches define identities through spatial vascular
networks. PVTree constructs palm vascular trees within a
cuboidal domain for multi-view projection, while LSAP-PV
further combines layered tissue absorption with conditional
diffusion for image synthesis~\cite{shang2025pvtree,shang2026lsappv}.
However, simplified geometric domains do not fully capture
how tissue shape constrains vessel distribution and embedding
depth, limiting the fidelity of vessel projections and
visibility across acquisition poses. We embed veins within
articulated hand tissue, constraining their distribution by
tissue geometry and coupling their deformation with the tissue.

\subsection{Image Style Translation}

Unpaired image translation learns cross-domain mappings
through distribution matching and content constraints,
including cycle consistency~\cite{zhu2017cyclegan,park2020cut}.
Diffusion bridges model translation as a gradual stochastic
process. BBDM and I$^2$SB require paired training endpoints,
but synthetic vascular distributions lack corresponding real
acquisitions~\cite{li2023bbdm,liu2023i2sb}.
UNSB supports unpaired translation through adversarial
optimization and regularization~\cite{kim2024unsb}.
However, domain matching and generic content constraints do
not directly constrain specified vessel locations and
distributions, which form the basis of vascular identity.

Other methods construct supervision through condition
prediction, structure extraction, or cycle
mappings~\cite{ozbey2023syndiff,udtdiffusion2025,zou2026cyclediff,shang2026lsappv}.
The resulting pseudo-pairs depend on prediction or extraction
accuracy; condition errors can introduce structure--image
mismatches into diffusion training.
Our proposed CycleBridge pairs cycle-reconstructed images
with their original real observations to learn appearance
refinement within the infrared image domain.
A shared mapping constructs image conditions during training
and synthesis, while regional constraints maintain their
correspondence with the respective vascular distributions.

\section{Method}
\subsection{Overview and Problem Formulation}
\label{sec:overview}

We formulate finger vein synthesis as conditional generation given a 3D identity and acquisition parameters. An identity $\mathcal{I}$ comprises hand geometry and its embedded veins, while acquisition parameters $\nu$ specify articulation and viewpoint. Deformation and projection produce a structural observation $a$, which CycleBridge converts into a near-infrared image $x$:
\begin{equation}
	a = \Pi_{\nu}(\mathcal{I}), \qquad
	x \sim p_{\eta}\!\left(x \mid G(a)\right).
	\label{eq:overview}
\end{equation}
Here, $\Pi_{\nu}$ denotes the acquisition process, $G$ maps structural observations to image conditions, and $p_{\eta}$ is a conditional diffusion bridge. Varying $\nu$ while keeping $\mathcal{I}$ fixed produces different observations of the same finger. CycleBridge learns from cycle reconstructions paired with their original real images, without requiring real counterparts of synthetic identities. We describe 3D identity modeling, acquisition modeling,
and CycleBridge below.

\begin{figure*}[t]
	\centering
	\includegraphics[width=\textwidth]{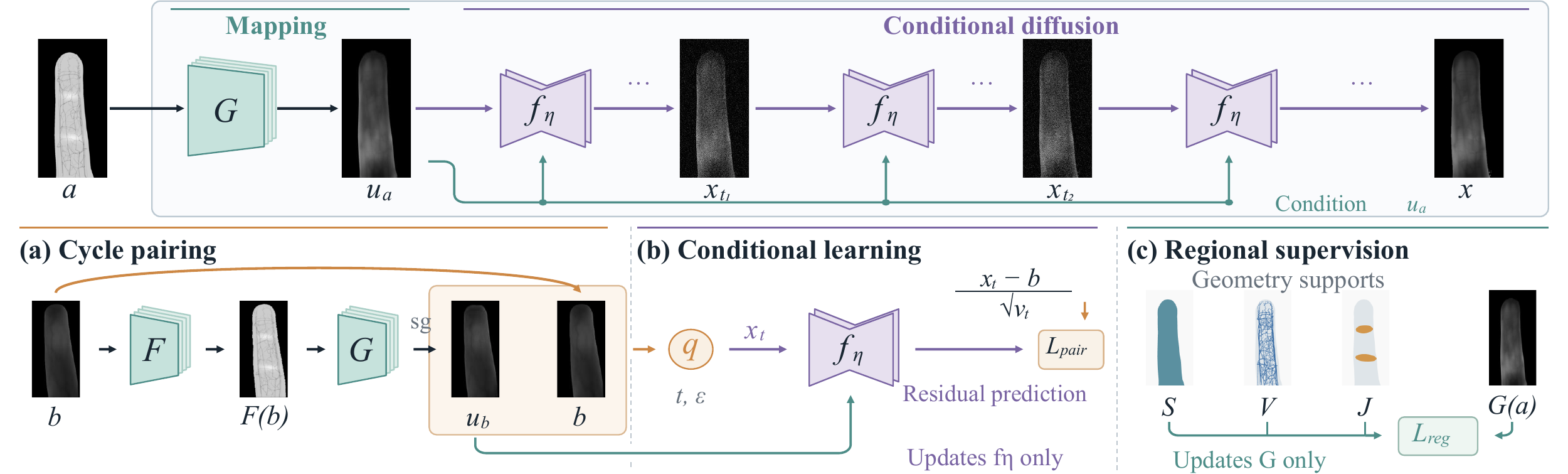}
\caption{
	CycleBridge for near-infrared vein rendering.
	Top: $G$ maps a structural observation $a$ to the
	initial image $u_a$, which conditions the diffusion
	process throughout sampling.
	(a) Cycle reconstruction produces the training pair
	$(u_b,b)$, where $u_b=\operatorname{sg}[G(F(b))]$
	and $\operatorname{sg}$ denotes stop-gradient.
	(b) Bridge states sampled from $q$ supervise
	$f_\eta$ through $\mathcal{L}_{\mathrm{pair}}$,
	updating only the diffusion network.
	(c) Geometric fields $S$, $V$, and $J$ constrain
	$G(a)$ through $\mathcal{L}_{\mathrm{reg}}$.
}
	\label{fig:renderer}
\end{figure*}
\subsection{3D Venous Identity}
\label{sec:identity}

We jointly define hand geometry and embedded veins in a canonical pose. A vascular identity comprises not only vessel morphology and connectivity, but also vessel locations within the tissue, which affect their projections and visibility across views. We represent an identity as
\begin{equation}
	\mathcal{I}_i =
	\left(
	\mathcal{M}_{\boldsymbol{\beta}_i},
	\mathcal{G}_i,
	\mathcal{W}_i
	\right),
	\label{eq:identity}
\end{equation}
where $\mathcal{M}_{\boldsymbol{\beta}_i}$ is the canonical tissue surface, $\mathcal{G}_i$ is a vascular graph encoding centerlines, radii, and connectivity, and $\mathcal{W}_i$ binds the tissue and vessels to a shared articulated skeleton. As shown in Fig.~\ref{fig:venous_identity}, the full hand provides the geometric and kinematic reference. We generate veins within the index, middle, and ring fingers, assigning each target finger a separate recognition label.

We define tissue coordinates $(s,\theta,d)$ for vascular placement
relative to the hand surface and joints represented by
MANO~\cite{romero2017mano}, where $s$ denotes longitudinal position,
$\theta$ the circumferential angle within the local cross-section,
and $d$ the radial depth beneath the skin. These coordinates map
to 3D positions through
\begin{equation}
	\begin{aligned}
		\Phi_{\boldsymbol{\beta}}(s,\theta,d)
		={}& \mathbf{c}_{\boldsymbol{\beta}}(s)+ \big[R_{\boldsymbol{\beta}}(s,\theta)
		- d_{\mathrm{eff}}\big]\,
		\mathbf{r}_{\boldsymbol{\beta}}(s,\theta),
	\end{aligned}
	\label{eq:tissue_coordinates}
\end{equation}
where $\mathbf{c}(s)$ is the local cross-section center,
$\mathbf{r}(s,\theta)$ a radial unit vector, and $R(s,\theta)$
the distance from the center to the skin boundary along this
radial direction. The effective depth $d_{\mathrm{eff}}$ is
measured inward from the skin along the same radial line and
bounded by the local radius. This parameterization adapts
vessel placement to local tissue shape, as illustrated in
Fig.~\ref{fig:supp_vascular_construction} in the supplementary.

We encode regional venous anatomy as spatial territories
and admissible connections within finger tissue. These territories distinguish superficial palmar and dorsal veins, communicating vessels, and selected deep companion routes~\cite{lhuaire2022venous}. Joint locations, circumferential ranges, and depth intervals define these territories. We sample route anchors within each territory and connect them according to admissible regional relationships. This produces variation in vessel trajectories and connectivity within a consistent anatomical organization.

We formulate local branching as region-constrained stochastic growth within finger tissue.
Stochastic L-system rules~\cite{sweeney2024vsystem, brown2024physics} define candidate extensions, while anatomical territories restrict their trajectories and admissible connections.
Branch acceptance requires tissue containment~\cite{sexton2025rapid}, central exclusion, and inter-vessel clearance. The central exclusion region approximates the space occupied by the phalanges. The resulting tissue geometry, vascular network, and deformation bindings remain fixed across acquisitions of the same identity.

\subsection{Acquisition Modeling}
\label{sec:acquisition}

Identity and acquisition are controlled separately by
$\mathcal{I}_i$ and $\nu_j$. Keeping $\mathcal{I}_i$ fixed
while varying articulation, viewpoint, projection scale,
and translation in $\nu_j$ yields different observations
of the same identity. The binding $\mathcal{W}_i$ couples
tissue and vascular deformation while preserving vascular
connectivity.

We represent each palmar-side acquisition by three
geometry-derived fields: finger support $S_{ij}$,
joint-region cues $J_{ij}$, and vascular response $V_{ij}$. The vascular response combines projected vessel thickness
with a depth-dependent visibility weight.
Depth is measured from the tissue surface along the viewing
direction, distinct from the radial embedding depth used
to define the identity.
The structural observation is
\begin{equation}
	a_{ij}
	=
	S_{ij}
	\big[g_f+(g_j-g_f)J_{ij}\big]
	(1-V_{ij}),
	\label{eq:structural_observation}
\end{equation}
where $g_f$ and $g_j$ specify tissue and joint-region intensities. The structural observation enters CycleBridge through $G$,
while $(S_{ij},J_{ij},V_{ij})$ provide regional supervision
for the mapped image.

\begin{table*}[t]
	\centering
	\renewcommand{\arraystretch}{0.1}
	
	\setlength{\tabcolsep}{5pt}
	\caption{
		Recognition performance with synthetic training,
		real-data fine-tuning, and increasing synthetic
		dataset size.
	}
	\label{tab:main_results}
	\resizebox{\textwidth}{!}{\begin{tabular}{lcccc*{5}{S[table-format=1.4,mode=text]}}
			\toprule
			\multirow{2}{*}{Method}
			& \multicolumn{3}{c}{Configs}
			& \multirow{2}{*}{FT w/ Real}
			& \multicolumn{5}{c}{Performance (TAR@FAR=1e-6) $\uparrow$} \\
			\cmidrule(lr){2-4}
			\cmidrule(lr){6-10}
			& \#IDs & \#per ID & \#Images
			&
			& {SDUMLA-FV} & {UTFVP}
			& {MMCBNU\_6000} & {THU-FV3} & {Avg.} \\
			\midrule
			Real data
			& 1.1K & -- & 8K & {\XSolidBrush}
			& 0.4677 & 0.8019 & 0.8641 & 0.6968 & 0.7076 \\
			HKPU-SynFV~\cite{hillerstrom2014generating}
			& 1K & 10 & 10K & {\XSolidBrush}
			& 0.3740 & 0.4731 & 0.8039 & 0.5948 & 0.5615 \\
			Ou \emph{et al.}~\cite{ou2022gan}
			& 1K & 10 & 10K & {\XSolidBrush}
			& 0.3662 & 0.5426 & 0.7308 & 0.4783 & 0.5295 \\
			FVeinSyn~\cite{wang2026fveinsyn}
			& 1K & 10 & 10K & {\XSolidBrush}
			& 0.4266 & 0.7426 & 0.7835 & 0.7136 & 0.6666 \\
			VeinPose3D (Ours)
			& 1K & 10 & 10K & {\XSolidBrush}
			& {\textbf{0.5333}} & {\textbf{0.9046}}
			& {\textbf{0.8782}} & {\textbf{0.7523}}
			& {\textbf{0.7671}} \\
			\midrule
			HKPU-SynFV~\cite{hillerstrom2014generating}
			& 1K & 10 & 10K & {\CheckmarkBold}
			& 0.4893 & 0.8278 & 0.8845 & 0.7848 & 0.7466 \\
			Ou \emph{et al.}~\cite{ou2022gan}
			& 1K & 10 & 10K & {\CheckmarkBold}
			& 0.5122 & 0.8843 & 0.9098 & 0.6849 & 0.7478 \\
			FVeinSyn~\cite{wang2026fveinsyn}
			& 1K & 10 & 10K & {\CheckmarkBold}
			& 0.5987 & 0.8870 & 0.9403 & 0.8101 & 0.8090 \\
			VeinPose3D (Ours)
			& 1K & 10 & 10K & {\CheckmarkBold}
			& {\textbf{0.6019}} & {\textbf{0.9398}}
			& {\textbf{0.9588}} & {\textbf{0.9083}}
			& {\textbf{0.8522}} \\
			\midrule
			VeinPose3D (Ours)
			& 1K & 50 & 50K & {\CheckmarkBold}
			& 0.6616 & 0.9537 & 0.9647 & 0.9314 & 0.8779 \\
			VeinPose3D (Ours)
			& 2K & 50 & 100K & {\CheckmarkBold}
			& 0.6904 & 0.9667 & 0.9692 & 0.9628 & 0.8973 \\
			VeinPose3D (Ours)
			& 1K & 100 & 100K & {\CheckmarkBold}
			& 0.7000 & 0.9722 & 0.9619 & 0.9721 & 0.9016 \\
			VeinPose3D (Ours)
			& 2K & 100 & 200K & {\CheckmarkBold}
			& 0.7465 & 0.9787 & 0.9692 & 0.9738 & 0.9171 \\
			VeinPose3D (Ours)
			& 3K & 100 & 300K & {\CheckmarkBold}
			& {\textbf{0.7715}} & {\textbf{0.9880}}
			& {\textbf{0.9741}} & {\textbf{0.9852}}
			& {\textbf{0.9297}} \\
			\bottomrule
	\end{tabular}}
\end{table*}

\subsection{CycleBridge for Infrared Vein Rendering}
\label{sec:cyclebridge}

CycleBridge constructs diffusion training endpoints through cycle
reconstruction to learn infrared appearance from unpaired data.
Unlike diffusion bridges that require given paired
endpoints, we pair cycle-reconstructed images
with their original real observations to learn appearance refinement
within the target image domain. Let $\mathcal{A}$ and $\mathcal{B}$
denote the structural and real image domains, respectively.
We learn mappings $G:\mathcal{A}\rightarrow\mathcal{B}$ and
$F:\mathcal{B}\rightarrow\mathcal{A}$. For each real image $b$,
we construct
\begin{equation}
	(u_b,b), \qquad u_b=G(F(b)),
	\label{eq:cycle_pair}
\end{equation}
where $u_b$ serves as the condition and $b$ as the target, without
requiring measured counterparts of synthetic identities.
At generation, the condition is $u_a=G(a)$, so training and
generation both use outputs of the shared mapping $G$.

We train the mappings with adversarial, cycle-consistency, and
identity-mapping losses~\cite{zhu2017cyclegan}, together with
regional constraints on $G(a)$:
\begin{equation}
	\mathcal{L}_{\mathrm{map}}
	=
	\mathcal{L}_{\mathrm{adv}}
	+ \lambda_c
	\big(
	\mathcal{L}_{\mathrm{cyc}}
	+ \lambda_i\mathcal{L}_{\mathrm{id}}
	\big)
	+ \lambda_r\mathcal{L}_{\mathrm{reg}}.
	\label{eq:mapping_loss}
\end{equation}
The regional term $\mathcal{L}_{\mathrm{reg}}$ uses $(S,J,V)$
to suppress responses outside the finger and enforce darker
vessels and brighter vessel-free joint regions relative to
neighboring tissue. Vessel contrast is evaluated separately
within joint and non-joint regions to account for tissue intensity
differences, preserving spatial information from the synthetic
vascular distribution in the image condition.
Detailed definitions of the regional losses are provided in
Sec.~\ref{sec:supp_regional_constraints} in the supplementary.

The diffusion bridge samples an intermediate state $x_t$ between
the real target $b$ and its cycle reconstruction $u_b$:
\begin{equation}
	x_t
	=
	\frac{\bar{v}_t b+v_tu_b}{v_t+\bar{v}_t}
	+
	\sqrt{\frac{v_t\bar{v}_t}{v_t+\bar{v}_t}}\,\epsilon,
	\qquad
	\epsilon\sim\mathcal{N}(0,\mathbf{I}),
	\label{eq:bridge_state}
\end{equation}
where $v_t$ and $\bar{v}_t$ are the diffusion variances accumulated
over $[0,t]$ and $[t,1]$, respectively. The conditional network
$f_\eta(x_t,t,u_b)$ learns the normalized residual to the real
endpoint through
\begin{equation}
	\mathcal{L}_{\mathrm{pair}}
	=
	\mathbb{E}_{b,t,\epsilon}
	\left[
	\left\|
	f_\eta(x_t,t,u_b)
	- \frac{x_t-b}{\sqrt{v_t}}
	\right\|_2^2
	\right].
	\label{eq:bridge_loss}
\end{equation}

This loss updates only the bridge network; $F$ and $G$ are
optimized separately with $\mathcal{L}_{\mathrm{map}}$.

At generation, we initialize reverse sampling from $u_a=G(a_{ij})$ and keep this condition fixed throughout the process, yielding $x_{ij}\sim p_\eta(x\mid G(a_{ij}))$. Generation requires only $G$ and the conditional bridge, while $F$ is used to construct training pairs.

\begin{figure*}[t]
	\centering
	\includegraphics[width=\textwidth]{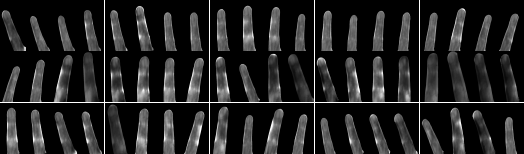}
\caption{
	Near-infrared samples generated by VeinPose3D for a
	single finger identity across controlled acquisition
	poses.
}
	\label{fig:pose_samples}
\end{figure*}

\section{Experiments}
\subsection{Experimental Setup}
\label{sec:experimental_setup}

\paragraph{Datasets.}
We train the generation model on HKPU-FV~\cite{kumar2012human},
PLUS-FV3~\cite{kauba2018focussing}, and
FV-USM~\cite{asaari2014fusion}, which contain complete finger regions, and evaluate recognition performance on SDUMLA-FV~\cite{yin2011sdumla},
UTFVP~\cite{ton2013high},
MMCBNU\_6000~\cite{lu2013available}, and
THU-FVFDT3~\cite{yang2014database}. Each recognition dataset is split equally into identity-disjoint training and test sets. PLUSVein-FR~\cite{prommegger2019longitudinal} is used to evaluate recognition under longitudinal finger rotation.

\paragraph{Generation Model Configuration.}
The input resolution is $320\times160$, with a batch size of 32. We first train the mappings for 8,000 steps, followed by 20,000 steps of diffusion bridge training. The mappings are frozen for the first 10,000 bridge steps and subsequently updated once every 10 steps. We optimize the mappings with Adam~\cite{kingma2015adam} at an initial learning rate of $2\times10^{-5}$, reduced to $2\times10^{-7}$ when updates resume. The bridge uses AdamW~\cite{loshchilov2019adamw} with learning rates of $10^{-4}$ and $10^{-5}$ in the two stages, respectively.

\paragraph{Recognition Model Configuration.}
We use ArcFace~\cite{deng2019arcface} with a ResNet-100~\cite{he2016resnet} backbone and 512-dimensional embeddings, setting the scale and angular margin to 64 and 0.5, respectively. Input ROIs are resized to $100\times300$, with CLAHE and mild Gaussian smoothing applied to real images. Recognition training and real-data fine-tuning each run for 20 epochs with a batch size of 256. We use SGD with momentum 0.9 and weight decay $5\times10^{-4}$. The initial training learning rate is 0.1 with polynomial decay, while fine-tuning uses a constant learning rate of 0.01. All experiments are conducted on four NVIDIA RTX 4090 GPUs.

\begin{figure}[t]
	\centering
	\includegraphics[width=\linewidth]{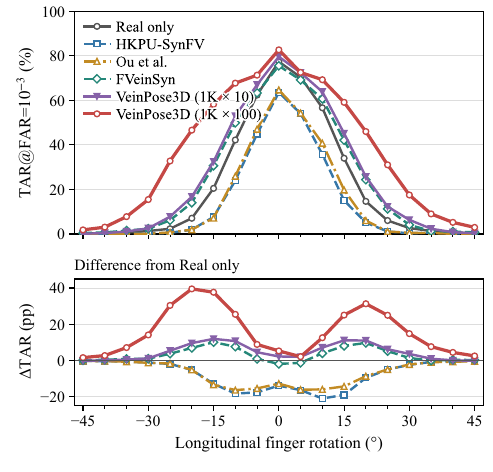}
\caption{
	Recognition under longitudinal finger rotation on PLUSVein-FR.
	Top: TAR across probe angles.
	Bottom: TAR difference from the real-only baseline.
}
	\label{fig:rotation_robustness}
\end{figure}
\subsection{Performance Comparison}
\label{sec:main_results}

Tab.~\ref{tab:main_results} compares VeinPose3D with
HKPU-SynFV~\cite{hillerstrom2014generating},
Ou et al.~\cite{ou2022gan}, and
FVeinSyn~\cite{wang2026fveinsyn} on four real datasets.
For the matched-scale comparison, each training set contains
1,000 synthetic identities with 10 images per identity. We evaluate recognition models trained solely on synthetic data and those subsequently fine-tuned on real training data.

\paragraph{Recognition with synthetic data.}
Our method performs best on all four datasets, achieving an average TAR of 76.71\%, exceeding FVeinSyn by 10.05 percentage points and the real-only baseline of 70.76\%. On UTFVP, TAR improves from 74.26\% with FVeinSyn to 90.46\%. These results show that our synthetic data provides more effective recognition supervision at the same dataset size.

After real-data fine-tuning, our method retains its lead across all four datasets, reaching an average TAR of 85.22\% compared with 80.90\% for FVeinSyn. The gain on THU-FV3 reaches 9.82 percentage points. The advantage of our synthetic pre-training therefore persists after fine-tuning, improving recognition with limited real training data.

\paragraph{Effect of dataset scale.}
Increasing both the number of identities and the number of images per identity further improves average recognition performance. With 1,000 identities, increasing images per identity from 10 to 100 raises the average TAR after fine-tuning from 85.22\% to 90.16\%. With 100 images per identity, increasing identities from 1,000 to 3,000 further raises it to 92.97\%. Both broader identity coverage and additional acquisition observations per identity yield further gains.

\subsection{Effects of Longitudinal Finger Rotation}
\label{sec:longitudinal_rotation}

Standard 2D augmentation can simulate translation, scale,
and brightness changes, but cannot fully reproduce
longitudinal finger rotation, a common and challenging
acquisition variation that alters vessel projections and
visibility~\cite{qin2024multiview}.
We evaluate rotation robustness on PLUSVein-FR, using
frontal images for enrollment and real images at
different rotation angles as probes. In this experiment, all models were trained for 50 epochs.

Fig.~\ref{fig:rotation_robustness} compares each synthetic
training set with the real-only baseline. HKPU-SynFV and
Ou et al.\ yield lower TAR than real-only training, while
FVeinSyn improves recognition on rotated probes. At the
same scale of 1,000 identities and 10 images per identity,
VeinPose3D outperforms FVeinSyn, the strongest synthetic
baseline. FVeinSyn approximates axial rotation over a default
range of $-10^\circ$ to $+10^\circ$, whereas VeinPose3D
projects the same embedded vascular network from each
acquisition pose.

With the number of identities fixed at 1,000, increasing
the number of views per identity from 10 to 100 yields
larger gains at moderate rotations than near the frontal
view. As the lower panel shows, the advantage over real-only
training is smaller between $-5^\circ$ and $+5^\circ$.
Real training images already include mild longitudinal
rotations, giving the real-only recognizer some tolerance
to these small pose changes.

\begin{table}[t]
	\centering
	\caption{
		Cross-dataset generalization with and without
		VeinPose3D pre-training.
		Rows indicate source datasets and columns indicate
		test datasets.
		(TAR@FAR=$10^{-3}$).
	}
	\label{tab:cross_dataset}
	\small
	\setlength{\tabcolsep}{2pt}
	\resizebox{\columnwidth}{!}{%
		\begin{tabular}{l|*{8}{S[table-format=1.4,mode=text]}}
			\toprule
			\diagbox{Train}{Test}
			& \multicolumn{2}{c}{SDUMLA-FV}
			& \multicolumn{2}{c}{UTFVP}
			& \multicolumn{2}{c}{MMCBNU\_6000}
			& \multicolumn{2}{c}{THU-FV3} \\
			\cmidrule(lr){2-3}
			\cmidrule(lr){4-5}
			\cmidrule(lr){6-7}
			\cmidrule(lr){8-9}
			PT w/ Syn
			& {\XSolidBrush} & {\CheckmarkBold}
			& {\XSolidBrush} & {\CheckmarkBold}
			& {\XSolidBrush} & {\CheckmarkBold}
			& {\XSolidBrush} & {\CheckmarkBold} \\
			\midrule
			SDUMLA-FV
			& {--} & {--}
			& 0.8829 & 0.9903
			& 0.9570 & 0.9816
			& 0.7774 & 0.9867 \\
			UTFVP
			& 0.7351 & 0.9019
			& {--} & {--}
			& 0.9213 & 0.9702
			& 0.7179 & 0.9771 \\
			MMCBNU\_6000
			& 0.7629 & 0.8790
			& 0.8907 & 0.9801
			& {--} & {--}
			& 0.8196 & 0.9799 \\
			THU-FV3
			& 0.7457 & 0.8790
			& 0.8750 & 0.9894
			& 0.9440 & 0.9775
			& {--} & {--} \\
			\midrule
			Avg.
			& 0.7479 & 0.8866
			& 0.8829 & 0.9866
			& 0.9408 & 0.9764
			& 0.7716 & 0.9812 \\
			Imp.
			& \multicolumn{2}{c}{$\nearrow$ \textbf{+0.1387}}
			& \multicolumn{2}{c}{$\nearrow$ \textbf{+0.1037}}
			& \multicolumn{2}{c}{$\nearrow$ \textbf{+0.0357}}
			& \multicolumn{2}{c}{$\nearrow$ \textbf{+0.2096}} \\
			\bottomrule
		\end{tabular}%
	}
\end{table}

\begin{table}[t]
	\centering
	\small
	\setlength{\tabcolsep}{9pt}
	\caption{
		Synthetic dataset evaluation.
	}
	\label{tab:dataset_evaluation}
	\begin{tabular}{l*{3}{S[table-format=3.2,mode=text]}}
		\toprule
		Dataset
		& {$U_{\mathrm{class}} \uparrow$}
		& {$C_{\mathrm{intra}} \uparrow$}
		& {$D_{\mathrm{intra}} \uparrow$} \\
		\midrule
		Ou \emph{et al.}~\cite{ou2022gan}
		& 24.57 & {--} & {--} \\
		BTUSyn~\cite{hillerstrom2014generating}
		& 19.19 & 99.98 & 3.28 \\
		FVeinSyn~\cite{wang2026fveinsyn}
		& 99.83 & {\textbf{100.00}} & {\textbf{89.67}} \\
		\midrule
		VeinPose3D (Ours)
		& {\textbf{100.00}} & 99.75 & 78.68 \\
		\bottomrule
	\end{tabular}
\end{table}
\subsection{Cross-Dataset Generalization}
\label{sec:cross_dataset}

We evaluate cross-dataset generalization by training or fine-tuning a recognizer on each complete real dataset and testing it directly on the other three. We compare training from scratch with synthetic pre-training followed by source-dataset fine-tuning. Pre-training uses 3,000 synthetic identities with 100 images per identity. Tab.~\ref{tab:cross_dataset} compares cross-dataset recognition performance with and without VeinPose3D pre-training.

Synthetic pre-training improves performance in all 12 source--target combinations. Averaged over the three source datasets for each target, TAR increases by 13.87, 10.37, 3.57, and 20.96 \% on SDUMLA-FV, UTFVP, MMCBNU\_6000, and THU-FV3, respectively. The largest gain occurs on THU-FV3, where average TAR rises from 77.16\% to 98.12\%, with all three source-specific results exceeding 97\%. Gains also persist when the real-only baseline is already strong, as on MMCBNU\_6000, where average TAR improves from 94.08\% to 97.64\%. These results show that synthetic pre-training improves recognition on unseen acquisition domains, with its benefits retained after source-dataset fine-tuning.

\subsection{Synthetic Dataset Evaluation}
\label{sec:dataset_evaluation}

\begin{figure}[t]
	\centering
	\includegraphics[width=\linewidth]{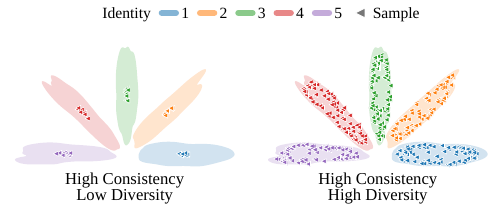}
\caption{
	Within-identity feature distributions for real finger vein
	images (left) and VeinPose3D samples (right).
}
	\label{fig:feature_distributions}
\end{figure}

\begin{figure*}[!t]
	\centering
	\includegraphics[width=\textwidth]{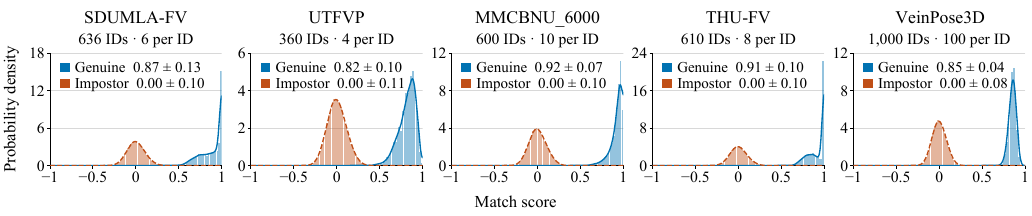}
	\caption{
		Genuine and impostor score distributions for four
		real finger vein datasets and data generated by
		VeinPose3D.}
	\label{fig:matching_scores}
\end{figure*}

Following DCFace~\cite{kim2023dcface}, we evaluate synthetic data in terms of identity uniqueness $U_{\mathrm{class}}$, intra-class consistency $C_{\mathrm{intra}}$, and intra-class diversity $D_{\mathrm{intra}}$. The first two metrics measure identity separation and consistency using distances between identity centers and distances from samples to their corresponding centers, respectively. For intra-class diversity, we follow the finger-vein-specific evaluation in FVeinSyn~\cite{wang2026fveinsyn}, which measures within-identity variation through feature distances. Tab.~\ref{tab:dataset_evaluation} summarizes these metrics across synthetic datasets. Fig.~\ref{fig:pose_samples} presents samples across acquisition poses, Fig.~\ref{fig:feature_distributions} visualizes within-identity feature distributions, and Fig.~\ref{fig:matching_scores} compares genuine and impostor matching scores for real and synthetic data.

\paragraph{Identity properties.}
As shown in Tab.~\ref{tab:dataset_evaluation}, VeinPose3D achieves 100.00\% identity uniqueness and 99.75\% intra-class consistency. Its intra-class diversity score is 78.68\%, compared with 89.67\% for FVeinSyn. This score is lower because our acquisition sequences include consecutive poses that are similar to one another.

\paragraph{Pose-dependent variation.}
Pose variation should produce different observations of the
same vascular identity. We examine this relationship through
the samples in Fig.~\ref{fig:pose_samples}, where changes in
hand pose alter the finger contour and vein projection while
retaining a shared 3D vascular structure. The feature
distributions in Fig.~\ref{fig:feature_distributions} further
illustrate within-identity variation. Together with the
near-perfect consistency score, these results indicate that
our method preserves identity across acquisition conditions.

\paragraph{Matching score distributions.}
The matching score distributions in Fig.~\ref{fig:matching_scores}
show a similar separation between genuine and impostor
comparisons for real and synthetic fingers. VeinPose3D's
mean genuine score of 0.85 falls within the range observed
on real datasets, while mean impostor scores are close to
zero for all five datasets.

\begin{figure}[!t]
	\centering
	\includegraphics[width=\columnwidth]{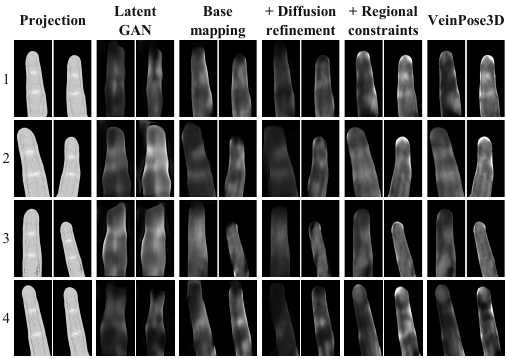}
\caption{
	Visual comparison of ablated variants.
		Within each row, the structure-conditioned variants share
		the same two projections of a single finger.
}
	\label{fig:ablation_qualitative}
\end{figure}

\subsection{Ablation Studies}
\label{sec:ablation}

We conduct ablation studies on 3D identity modeling, regional
constraints, and diffusion refinement. Each variant generates
1,000 identities with 50 images per identity and follows the
same evaluation protocol. Quantitative results
are reported in Tab.~\ref{tab:ablation}, with sample
comparisons in Fig.~\ref{fig:ablation_qualitative}.

\paragraph{3D identity modeling.}
The latent-only baseline lacks explicit spatial structure.
Some generated samples exhibit swollen contours, irregular
boundaries, and diffuse bright regions, with poorly defined
vein patterns. In contrast, 3D identities jointly define
tissue geometry and embedded veins, providing a shared
structural basis for observations across poses. With the
base image mapping, structure-conditioned generation
achieves an average TAR of 85.87\%, compared with 78.60\%
for the latent baseline, supporting the value of explicit
identity modeling for recognition training.

\paragraph{Regional constraints.}
Tissue intensity, joint appearance, and vein pattern have
distinct local characteristics that require targeted
supervision. Adding regional constraints raises the average
TAR of the base mapping from 85.87\% to 86.99\% and also
improves average recognition performance with diffusion
refinement. Fig.~\ref{fig:ablation_qualitative} illustrates
the corresponding changes in local intensity patterns.
These results support regional supervision as an additional
constraint beyond global appearance matching, helping
preserve structure relevant to recognition.

\paragraph{Diffusion refinement.}
The diffusion process further learns infrared appearance
from structure-guided initial images. The qualitative
results show changes in local intensity transitions and
vein patterns. Adding diffusion refinement alone achieves
an average TAR of 86.87\%, reaching 87.79\% when combined
with regional constraints. These results suggest that
learning more realistic infrared appearance helps reduce
the appearance gap between synthetic images and real
observations, thereby improving performance.
\begin{table}[t]
	\centering
	\caption{
		Component ablation of VeinPose3D.
		A: 3D identity modeling;
		B: regional constraints;
		C: diffusion refinement.
	}
	\label{tab:ablation}
	\renewcommand{\arraystretch}{0.95}
	\setlength{\tabcolsep}{3pt}
	\resizebox{\columnwidth}{!}{%
		\begin{tabular}{ccc*{5}{S[table-format=1.4,mode=text]}}
			\toprule
			\multicolumn{3}{c}{Components}
			& \multicolumn{5}{c}{
				Performance (TAR@FAR=$10^{-6}$) $\uparrow$
			} \\
			\cmidrule(lr){1-3}
			\cmidrule(lr){4-8}
			A & B & C
			& {SDUMLA-FV}
			& {UTFVP}
			& {MMCBNU\_6000}
			& {THU-FV3}
			& {Avg.} \\
			\midrule
			\XSolidBrush & \XSolidBrush & \XSolidBrush
			& 0.5816 & 0.8315 & 0.9308 & 0.8002 & 0.7860 \\
			\midrule
			\CheckmarkBold & \XSolidBrush & \XSolidBrush
			& 0.6560 & 0.9481 & 0.9237 & 0.9071 & 0.8587 \\
			\CheckmarkBold & \XSolidBrush & \CheckmarkBold
			& 0.6551 & 0.9548 & 0.9478 & 0.9050 & 0.8687 \\
			\CheckmarkBold & \CheckmarkBold & \XSolidBrush
			& 0.6608 & {\textbf{0.9565}}
			& 0.9378 & 0.9244 & 0.8699 \\
			
			\CheckmarkBold & \CheckmarkBold & \CheckmarkBold
			& {\textbf{0.6616}}
			& 0.9537
			& {\textbf{0.9647}}
			& {\textbf{0.9314}}
			& {\textbf{0.8779}} \\
			\bottomrule
		\end{tabular}%
	}
\end{table}

\section{Conclusion}
\label{sec:conclusion}

We presented VeinPose3D, a framework that synthesizes realistic near-infrared finger vein images by simulating acquisition from articulated 3D hands. Hand tissue and embedded veins jointly define identity, enabling independent control over identity and acquisition pose. CycleBridge refines infrared appearance through diffusion, learning from cycle reconstructions paired with their original real observations. Together, controllable acquisition simulation and diffusion refinement generate identity-consistent samples with realistic infrared appearance. Experiments on four real datasets demonstrate the effectiveness of the generated data for finger vein recognition and cross-dataset generalization.

\section*{LLM Usage Statement}
OpenAI Codex (GPT-6 Astra) was used to assist with editing or refining author-produced content. The authors reviewed the final content and take full responsibility for it.

\clearpage

\setcounter{section}{0}
\renewcommand{\theHsection}{supp.\Alph{section}}
\renewcommand{\theHfigure}{supp.\arabic{figure}}
\renewcommand{\theHtable}{supp.\arabic{table}}
\renewcommand{\theHequation}{supp.\arabic{equation}}
\setcounter{figure}{0}
\setcounter{table}{0}
\setcounter{equation}{0}
\renewcommand{\thesection}{\Alph{section}}
\renewcommand{\thefigure}{S\arabic{figure}}
\renewcommand{\thetable}{S\arabic{table}}
\renewcommand{\theequation}{S\arabic{equation}}

\maketitlesupplementary

The supplementary material includes the following:
\begin{itemize}
    \item Section~\ref{sec:supp_settings} describes the datasets,
    evaluation protocols, and metrics.
    \item Section~\ref{sec:supp_vascular_construction} details
    the 3D vascular network construction.
    \item Section~\ref{sec:supp_regional_constraints} defines
    the regional structural losses.
    \item Section~\ref{sec:supp_acquisition} specifies
    the acquisition settings.
    \item Section~\ref{sec:supp_results} presents additional
    samples, annotations, and per-angle recognition results.
\end{itemize}

\section{Detailed Experimental Settings}
\label{sec:supp_settings}

\subsection{Datasets}
\label{sec:supp_datasets}

\begin{figure*}[!b]
    \centering
    \includegraphics[width=\textwidth]{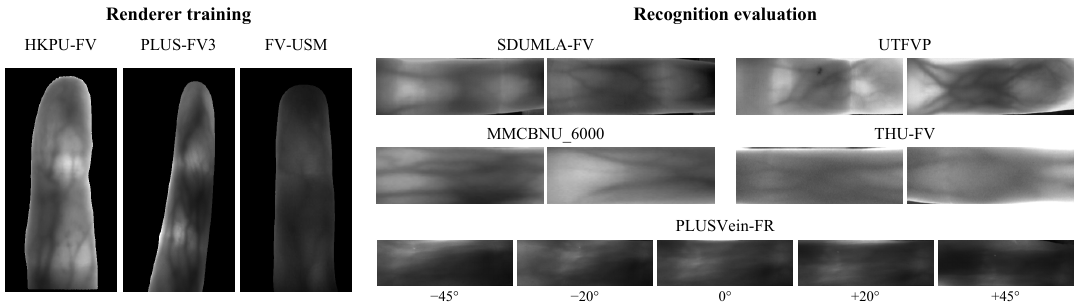}
    \caption{Real samples used for renderer training (left) and recognition evaluation (right). The bottom-right sequence shows longitudinal rotation samples from PLUSVein-FR.}
    \label{fig:real_datasets}
\end{figure*}

Fig.~\ref{fig:real_datasets} provides an overview of the real datasets used in our experiments.

\paragraph{Renderer training.}
CycleBridge is trained on 12,636 real images from HKPU-FV, PLUS-FV3 and FV-USM. These datasets retain complete finger regions and together contain 1,164 finger identities. Tab.~\ref{tab:supp_renderer_data} lists the training data.
We standardize finger orientation and extract fixed-size crops extending upward from the bottom-center of each image. We then remove
the image background using the Segment Anything Model
(SAM).
Real images and synthetic structural projections form two unpaired domains.

\begin{table}[htbp]
	\centering
	\caption{Real data used for CycleBridge training. Each finger defines one identity.}
	\label{tab:supp_renderer_data}
	\small
	\setlength{\tabcolsep}{5pt}
	\begin{tabular}{lcc}
		\toprule
		Dataset & Identities & Training images\\
		\midrule
		HKPU-FV & 312 & 3,132\\
		PLUS-FV3 & 360 & 3,600\\
		FV-USM & 492 & 5,904\\
		\midrule
		Total & 1,164 & 12,636\\
		\bottomrule
	\end{tabular}
\end{table}

\paragraph{Recognition evaluation.}
We evaluate recognition on SDUMLA-FV, UTFVP, MMCBNU\_6000 and THU-FV3. Each dataset is divided equally into identity-disjoint training and test sets, as detailed in Tab.~\ref{tab:supp_datasets}. The four training partitions provide 1,103 identities and 8,068 images for real-data training and fine-tuning; each test partition is evaluated separately. Cross-dataset evaluation instead trains or fine-tunes on one complete dataset and tests on the other three. PLUSVein-FR is used for longitudinal rotation evaluation.

\begin{table}[!htbp]
	\centering
	\caption{Recognition datasets and identity-disjoint splits. PLUSVein-FR lists the published PM45 subset.}
	\label{tab:supp_datasets}
	\small
	\setlength{\tabcolsep}{2pt}
	\begin{tabular}{@{}lcccccc@{}}
		\toprule
		& \multicolumn{2}{c}{Dataset} & \multicolumn{2}{c}{Training} & \multicolumn{2}{c}{Test}\\
		\cmidrule(lr){2-3}\cmidrule(lr){4-5}\cmidrule(lr){6-7}
		Dataset & IDs & Images & IDs & Images & IDs & Images\\
		\midrule
		SDUMLA-FV & 636 & 3,816 & 318 & 1,908 & 318 & 1,908\\
		UTFVP & 360 & 1,440 & 180 & 720 & 180 & 720\\
		MMCBNU\_6000 & 600 & 6,000 & 300 & 3,000 & 300 & 3,000\\
		THU-FV3 & 610 & 4,880 & 305 & 2,440 & 305 & 2,440\\
		\midrule
		PLUSVein-FR & 240 & 109,200 & -- & -- & -- & --\\
		\bottomrule
	\end{tabular}
\end{table}

\paragraph{Longitudinal rotation protocol.}
We use session 01 of PLUSVein-FR PM45 and sample 19 angles from $-45^\circ$ to $+45^\circ$ at $5^\circ$ intervals. Each finger is enrolled with its first $0^\circ$ capture. Genuine comparisons use the remaining four captures of that finger at each angle. Impostor comparisons pair each enrollment image with all captures of every other finger across the 19 angles. For each recognizer, these impostor scores are pooled to determine one threshold per target FAR, which remains fixed across angles. TAR is then computed separately at each signed angle. All recognizers are trained for 50 epochs for this challenging rotation setting.

\begin{figure*}[!t]
	\centering
	\includegraphics[width=\linewidth]{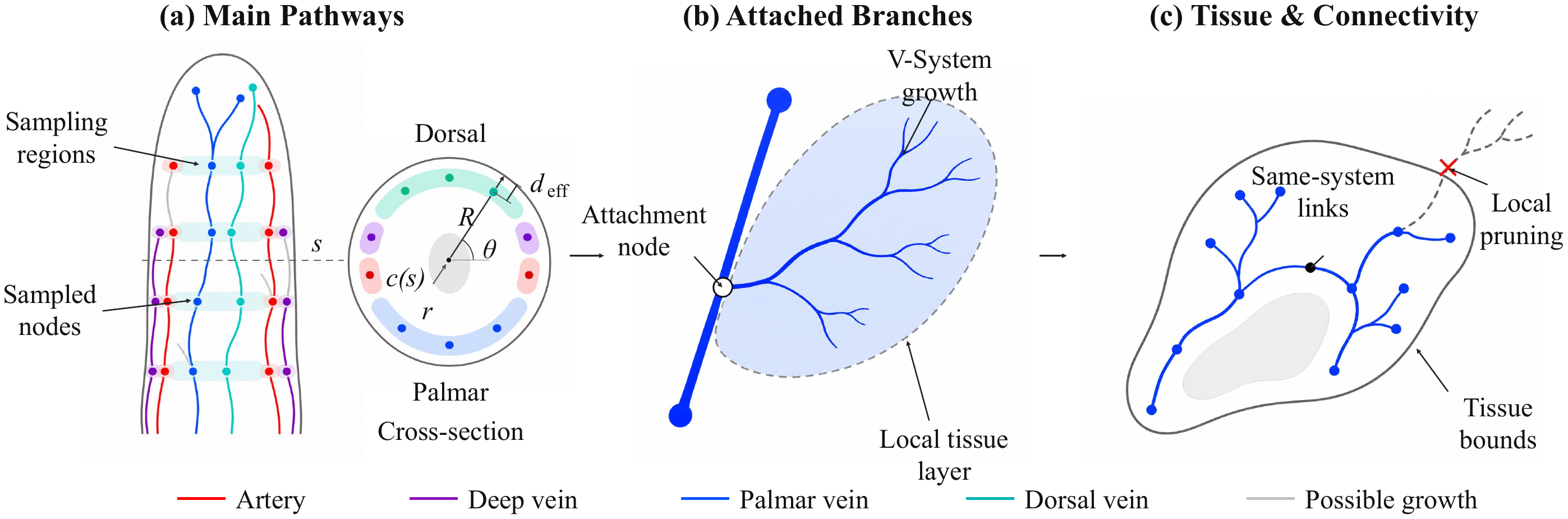}
	\caption{Construction of the 3D vascular network.
    (a) Regional node sampling, tissue coordinates, and main pathways.
    (b) Local branches attached to a main pathway.
    (c) Tissue constraints, local pruning, and same-system connections.}
    \label{fig:supp_vascular_construction}
\end{figure*}

\subsection{Evaluation Metrics}
\label{sec:supp_metrics}

\paragraph{Recognition performance.}
Matching scores are cosine similarities between recognition features. A comparison is accepted when its score is at least $\tau$. The true accept rate (TAR) and false accept rate (FAR) are defined as
\begin{equation}
	\mathrm{TAR}(\tau)=\frac{N_{\mathrm{TA}}(\tau)}{N_{\mathrm{G}}},
	\qquad
	\mathrm{FAR}(\tau)=\frac{N_{\mathrm{FA}}(\tau)}{N_{\mathrm{I}}}.
	\label{eq:supp_tar_far}
\end{equation}
Here, $N_{\mathrm{G}}$ and $N_{\mathrm{I}}$ are the total numbers of genuine and impostor comparisons, while $N_{\mathrm{TA}}(\tau)$ and $N_{\mathrm{FA}}(\tau)$ count their accepted comparisons. We report TAR at the FAR specified in each experiment. Within- and cross-dataset evaluation use all distinct unordered image pairs in each test set.

\paragraph{Identity uniqueness and consistency.}
Following DCFace, we evaluate identity uniqueness $U_{\mathrm{class}}$ and intra-class consistency $C_{\mathrm{intra}}$ in recognition feature space. Each synthetic dataset is evaluated with its corresponding synthetic-trained recognizer. Let $f_i^c$ denote the feature of sample $i$ from identity $c$. For $K$ identities with $N_c$ samples each, the identity center and cosine distance are
\begin{equation}
	\begin{aligned}
		\boldsymbol{\mu}_c&=\frac{1}{N_c}\sum_{i=1}^{N_c}f_i^c,\\
		d(f,f')&=1-\frac{f^\top f'}{\|f\|_2\|f'\|_2}.
	\end{aligned}
	\label{eq:supp_feature_distance}
\end{equation}
Uniqueness measures the proportion of distinct identities:
\begin{equation}
	U_{\mathrm{class}}=\frac{1}{K}\sum_{c=1}^{K}
	\mathbb{I}\!\left[
	d(\boldsymbol{\mu}_c,\boldsymbol{\mu}_k)>r\
	\right].
	\label{eq:supp_uniqueness}
\end{equation}
In a fixed identity order, each center is counted if it is farther than $r$ from all preceding centers;
Consistency measures the fraction of samples within distance $r$ of their own identity center:
\begin{equation}
	C_{\mathrm{intra}}=
	\frac{\sum_{c=1}^{K}\sum_{i=1}^{N_c}
		\mathbb{I}\!\left[d(f_i^c,\boldsymbol{\mu}_c)\leq r\right]}
	{\sum_{c=1}^{K}N_c}.
	\label{eq:supp_consistency}
\end{equation}
Here, $\mathbb{I}[\cdot]$ is the indicator function.

\paragraph{Intra-class diversity.}
Following FVeinSyn, we measure within-identity variation with a shared recognizer trained on aligned samples. Let $f_i^c$ denote the feature extracted by this recognizer from sample $i$ of identity $c$, and let $P_c$ denote the within-identity sample pairs used for evaluation. Diversity is defined as
\begin{equation}
	D_{\mathrm{intra}}=
	\frac{\sum_{c=1}^{K}\sum_{(i,j)\in P_c}
		\mathbb{I}\!\left[d(f_i^c,f_j^c)>r\right]}
	{\sum_{c=1}^{K}|P_c|}.
	\label{eq:supp_diversity}
\end{equation}

All three metrics use the fixed threshold $r=0.2$.

\section{3D Venous Network Construction}
\label{sec:supp_vascular_construction}

\paragraph{Main pathways.}
Fig.~\ref{fig:supp_vascular_construction} illustrates longitudinal
sampling regions and node placement within local cross-sections.
Palmar and dorsal veins each have four longitudinal sampling regions
positioned relative to joint landmarks, with circumferential ranges
and radial depths defining their extent within the tissue.
Nodes are placed inward from the local skin boundary along the
specified radial direction; embedding depth is not the shortest
distance to the 3D skin surface. We sample the node count in each
region and perturb node positions longitudinally and circumferentially.
Nodes in adjacent regions are grouped in circumferential order:
one-to-one pairs connect directly, whereas one-to-many or many-to-one
groups form local Y-shaped bifurcations or confluences, varying vessel
trajectories and connectivity across identities. Palmar--dorsal
communicating vessels and selected deep companion routes connect
to the superficial network at designated locations.

\paragraph{Attached branches.}
Each branch originates from a sampled point on a main pathway,
inserted as a shared attachment node, as illustrated in
Fig.~\ref{fig:supp_vascular_construction}(b). Its initial diameter
depends on the parent vessel, and stochastic L-system growth generates
local branching patterns. The branches are mapped into the curved
tissue layer around the attachment, following the finger surface
while retaining their connection to the main pathway.

\paragraph{Tissue constraints and local pruning.}
Candidate branches are checked for tissue containment, central
exclusion, and inter-vessel clearance, accounting for vessel radii,
as illustrated in Fig.~\ref{fig:supp_vascular_construction}(c).
Invalid branches undergo local steering adjustments. If these fail,
the branch and its dependent descendants are removed while the
remaining branches are retained. Additional connections are restricted
to compatible regions within the same vascular system, preserving
spatial and connectivity constraints during stochastic growth.

\begin{figure*}[!t]
	\centering
	\includegraphics[width=.78\textwidth]{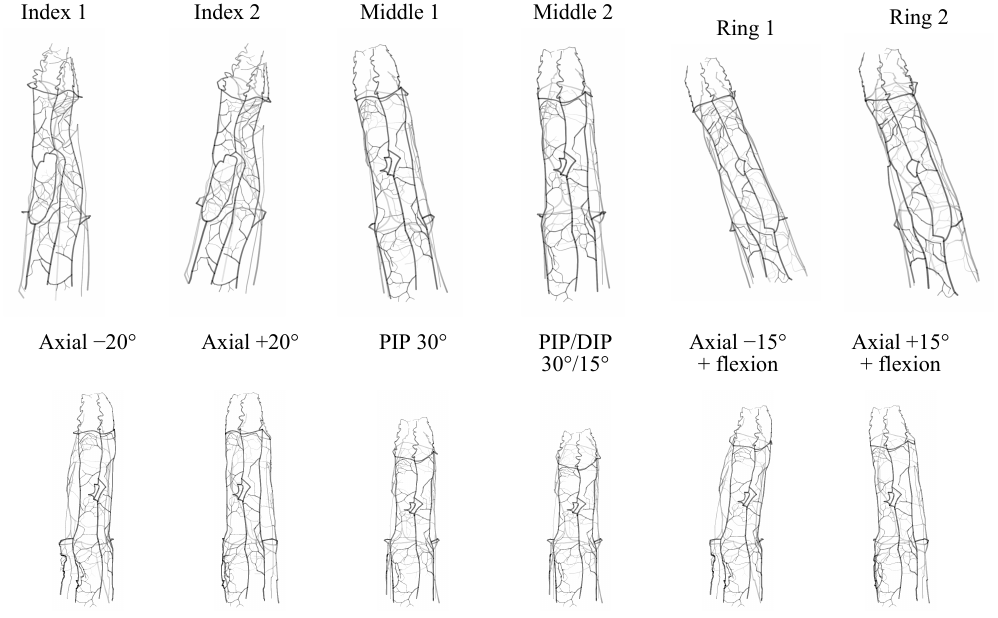}
	\caption{Vascular projections of the three target fingers (top) and six moderately challenging poses of the same middle finger (bottom).}
	\label{fig:veins}
\end{figure*}
\section{Regional Structural Constraints}
\label{sec:supp_regional_constraints}

The acquisition fields $(S,J,V)$ constrain the mapped image
$u_a=G(a)$ to preserve spatial correspondence with the input
structure. The regional loss comprises shape, vessel, and
joint terms:
\begin{equation}
	\mathcal{L}_{\mathrm{reg}}
	=\lambda_s\mathcal{L}_{\mathrm{shape}}
	+\lambda_v\mathcal{L}_{\mathrm{vein}}
	+\lambda_j\mathcal{L}_{\mathrm{joint}}.
	\label{eq:supp_regional_loss}
\end{equation}

With image intensities normalized to $[0,1]$, the shape loss is
\begin{equation}
	\mathcal{L}_{\mathrm{shape}}
	=\mu_B+\lambda_{\mathrm{top}}\mu_{B_k}
	+\lambda_{\mathrm{in}}\mu_T^{\mathrm{low}}.
	\label{eq:supp_shape_loss}
\end{equation}
Here, $\mu_B$ and $\mu_{B_k}$ denote the mean intensities of
the background and its highest-response fraction, respectively.
The background lies outside a slightly dilated finger support.
The term $\mu_T^{\mathrm{low}}$ averages the pixelwise intensity
deficit $[\tau-u_a]_+$ over non-vessel tissue, where $\tau$ is
the tissue intensity floor and $[z]_+=\max(z,0)$.
These terms suppress background responses, localized bright
artifacts, and dark voids within the tissue, respectively.

The vessel and joint terms share a local contrast formulation:
\begin{equation}
	\begin{aligned}
		\mathcal{L}_r&=\mathbb{E}\!\left[\rho\!\left([m_r-\Delta_r]_+\right)\right],\\
		&\qquad r\in\{\mathrm{vein},\mathrm{joint}\}.
	\end{aligned}
	\label{eq:supp_local_contrast}
\end{equation}
The expectation averages valid local windows, $\rho$ is the
Smooth L1 penalty, and $m_r$ is the contrast margin.
For vessels, $\Delta_r$ is the mean intensity of neighboring
vessel-free tissue minus that of the vessels. For joints,
it is the mean intensity of vessel-free joint regions minus
that of neighboring non-joint tissue. Reference-tissue means
are detached so that optimization acts on the target regions.

Vessel contrast is evaluated separately within joint and
non-joint regions to accommodate tissue intensity differences.
Joint brightening excludes crossing vessels and their
neighborhoods to avoid conflicting supervision. The regional loss supervises $G(a)$, preserving structural
correspondence in the image condition supplied to CycleBridge.

\section{Acquisition Parameter Settings}
\label{sec:supp_acquisition}

\paragraph{Reference acquisition.}
Each target finger is extended in the reference hand pose, while the other fingers remain flexed. The camera observes the palmar side. Longitudinal rotation is defined about the target finger's reference axis from the metacarpophalangeal (MCP) joint to the fingertip. The reference view has zero rotation, translation, and additional interphalangeal flexion, with unit projection scale. Hand shape, vascular connectivity, and tissue--vessel bindings remain fixed across acquisitions of the same identity.

\paragraph{Combined acquisition variation.}
Tab.~\ref{tab:acquisition_parameters} lists the ranges used for the main synthetic datasets. In-plane rotation, longitudinal rotation, projection scale, translation, and joint flexion vary jointly across acquisitions. The proximal and distal interphalangeal joints (PIP and DIP) control finger bending, while the target MCP angle remains fixed. Projection scale controls the apparent finger size in the image; translation is measured relative to the reference ROI width $W$ and height $H$ in its horizontal coordinate frame. Additional out-of-plane pitch is fixed at zero.

\begin{table}[!htbp]
	\centering
	\caption{Sampling ranges for the main synthetic datasets.}
	\label{tab:acquisition_parameters}
	\small
	\setlength{\tabcolsep}{5pt}
	\begin{tabular}{lc}
		\toprule
		Acquisition parameter & Sampling range \\
		\midrule
		In-plane rotation & $[-20^\circ,20^\circ]$ \\
		Longitudinal rotation & $[-15^\circ,15^\circ]$ \\
		Projection scale & $[0.80,1.20]$ \\
		Horizontal translation & $[-0.10W,0.10W]$ \\
		Vertical translation & $[-0.05H,0.05H]$ \\
		PIP flexion & $[0^\circ,15^\circ]$ \\
		DIP flexion & $[0^\circ,10^\circ]$ \\
		\bottomrule
	\end{tabular}
\end{table}

Smaller training configurations are sampled from the largest generated collection. Fig~\ref{fig:veins} shows vascular projections of the three target fingers and additional moderate pose variations of a single finger.

\begin{table}[!t]
	\centering
	\caption{Recognition under longitudinal finger rotation on PLUSVein-FR. Values are TAR@FAR=$10^{-3}$.}
	\label{tab:supp_rotation_values}
	\footnotesize
	\setlength{\tabcolsep}{2pt}
	\renewcommand{\arraystretch}{1.0}
	\newcommand{\rotationangle}[2]{\makebox[0.75em][c]{\ensuremath{#1}}\hspace{0.12em}\makebox[1.1em][r]{\ensuremath{#2}}}
	\begin{tabular*}{\linewidth}{@{\extracolsep{\fill}}r*{6}{S[table-format=1.4,mode=text,detect-weight=true]}@{}}
		\toprule
		\multirow{2}{*}{Angle ($^\circ$)} & {\multirow{2}{*}{Real only}} & {\multirow{2}{*}{\shortstack{HKPU-\\SynFV}}} & {\multirow{2}{*}{Ou et al.}} & {\multirow{2}{*}{FVeinSyn}} & \multicolumn{2}{c}{VeinPose3D (Ours)} \\
		\cmidrule(lr){6-7}
		& & & & & {$1\mathrm{K}\times10$} & {$1\mathrm{K}\times100$} \\
		\midrule
		\rotationangle{-}{45} & 0.0020 & 0.0000 & 0.0000 & {\underline{0.0041}} & 0.0010 & \bfseries 0.0184 \\
		\rotationangle{-}{40} & 0.0031 & 0.0000 & 0.0000 & {\underline{0.0072}} & 0.0041 & \bfseries 0.0307 \\
		\rotationangle{-}{35} & 0.0061 & 0.0010 & 0.0000 & {\underline{0.0154}} & 0.0113 & \bfseries 0.0779 \\
		\rotationangle{-}{30} & 0.0133 & 0.0020 & 0.0010 & 0.0236 & {\underline{0.0256}} & \bfseries 0.1547 \\
		\rotationangle{-}{25} & 0.0236 & 0.0051 & 0.0072 & 0.0615 & {\underline{0.0779}} & \bfseries 0.3279 \\
		\rotationangle{-}{20} & 0.0707 & 0.0195 & 0.0195 & 0.1404 & {\underline{0.1670}} & \bfseries 0.4662 \\
		\rotationangle{-}{15} & 0.2049 & 0.0768 & 0.0717 & 0.3064 & {\underline{0.3248}} & \bfseries 0.5820 \\
		\rotationangle{-}{10} & 0.4221 & 0.2398 & 0.2592 & 0.4990 & {\underline{0.5297}} & \bfseries 0.6773 \\
		\rotationangle{-}{5} & 0.6240 & 0.4488 & 0.4703 & 0.6332 & {\underline{0.6701}} & \bfseries 0.7131 \\
		\rotationangle{}{0} & 0.7736 & 0.6352 & 0.6465 & 0.7551 & {\underline{0.7961}} & \bfseries 0.8268 \\
		\rotationangle{+}{5} & 0.7039 & 0.5410 & 0.5430 & 0.6916 & {\underline{0.7244}} & \bfseries 0.7254 \\
		\rotationangle{+}{10} & 0.5666 & 0.3576 & 0.4078 & 0.6066 & {\underline{0.6383}} & \bfseries 0.6926 \\
		\rotationangle{+}{15} & 0.3402 & 0.1506 & 0.1977 & 0.4211 & {\underline{0.4518}} & \bfseries 0.5912 \\
		\rotationangle{+}{20} & 0.1465 & 0.0512 & 0.0605 & 0.2439 & {\underline{0.2572}} & \bfseries 0.4600 \\
		\rotationangle{+}{25} & 0.0605 & 0.0113 & 0.0113 & 0.1127 & {\underline{0.1230}} & \bfseries 0.3105 \\
		\rotationangle{+}{30} & 0.0266 & 0.0031 & 0.0051 & 0.0410 & {\underline{0.0635}} & \bfseries 0.1752 \\
		\rotationangle{+}{35} & 0.0133 & 0.0061 & 0.0041 & 0.0133 & {\underline{0.0236}} & \bfseries 0.0902 \\
		\rotationangle{+}{40} & 0.0072 & 0.0031 & 0.0010 & {\underline{0.0113}} & 0.0082 & \bfseries 0.0523 \\
		\rotationangle{+}{45} & 0.0041 & 0.0031 & 0.0000 & {\underline{0.0072}} & 0.0031 & \bfseries 0.0297 \\
		\bottomrule
	\end{tabular*}
\end{table}

\begin{figure*}[!t]
	\centering
	\includegraphics[width=.95\textwidth,height=.74\textheight,keepaspectratio]{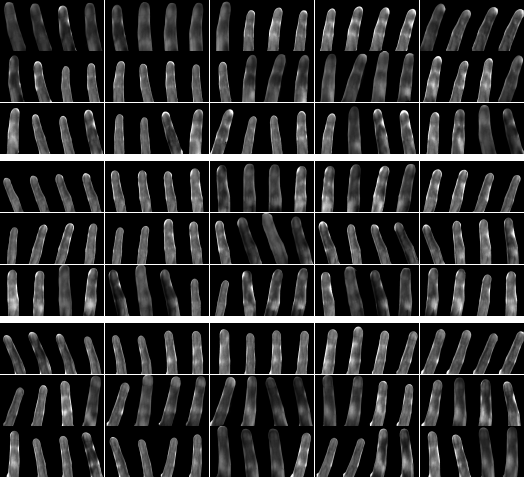}
	\caption{Additional near-infrared samples from VeinPose3D. The three groups show the index, middle, and ring fingers, respectively, with 20 acquisitions per row.}
	\label{fig:samples}
\end{figure*}

\begin{figure*}[!t]
	\centering
	\includegraphics[width=\linewidth]{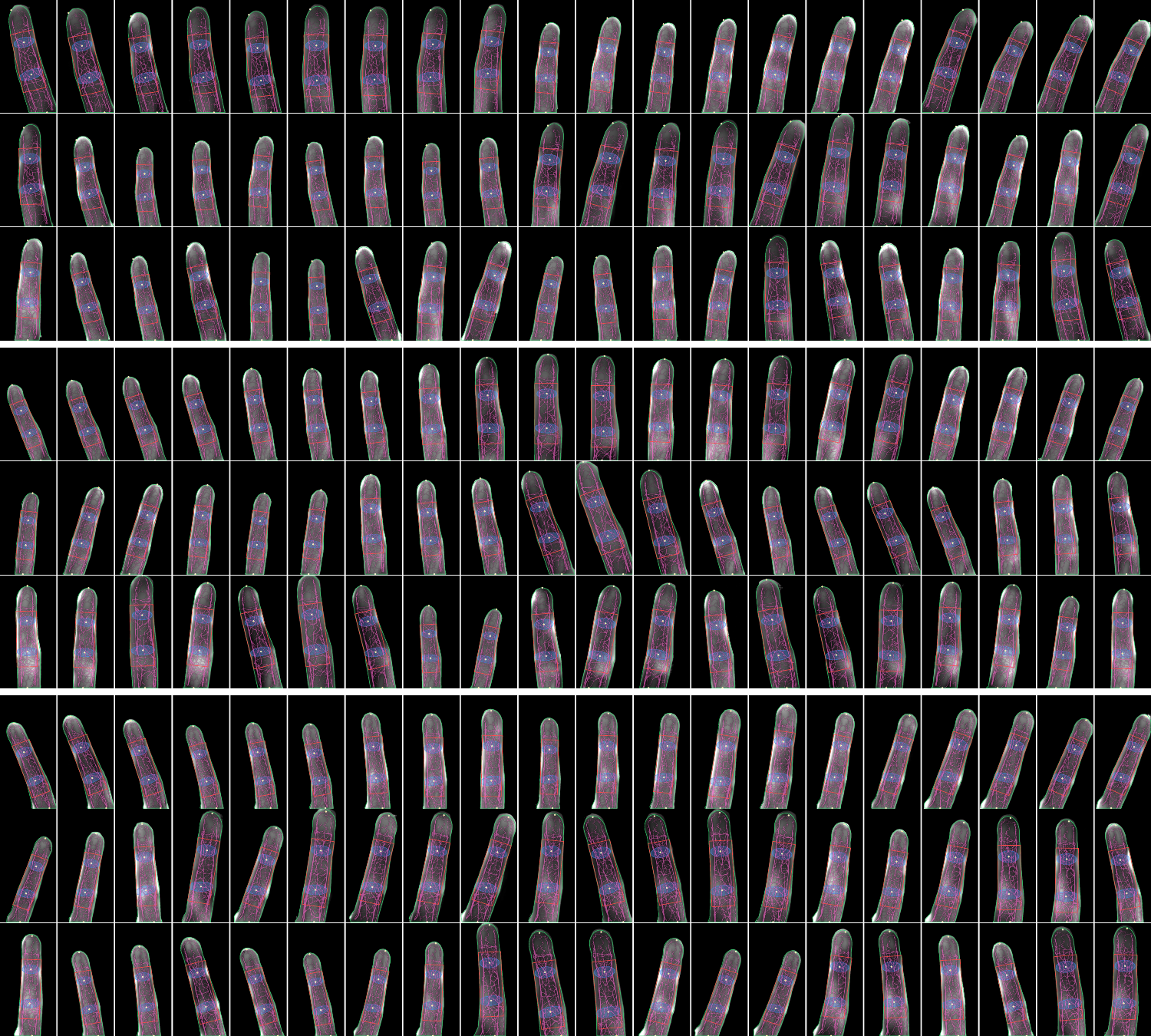}
	\caption{Annotation overlays on generated finger vein images. Green outlines mark finger contours, red rectangles mark rotated ROIs, white points mark projected keypoints, red lines show vein patterns, and blue regions show joint-region cues.}
	\label{fig:supp_annotations}
\end{figure*}

\paragraph{Longitudinal rotation setting.}
For the rotation experiment, we vary only longitudinal rotation and fix the other acquisition parameters at their reference values. Each of 1,000 identities is rendered at every integer angle from $-45^\circ$ to $45^\circ$, with nine additional independent renderings at $0^\circ$, giving 100 images per identity. The $1{,}000\times10$ configuration is constructed by randomly sampling 10 images per identity without replacement from the $1{,}000\times100$ dataset.

\section{Additional Experimental Results}
\label{sec:supp_results}

\subsection{Acquisition Variation}
\label{sec:supp_visual_acquisition}
We visualize acquisition variations for the index, middle,
and ring fingers, with 60 observations per finger in
Fig.~\ref{fig:samples}. Across acquisitions of the same hand–vein model, pose changes jointly affect the finger contour, vein projection, and local infrared appearance.
The examples illustrate how VeinPose3D produces diverse
observations through simulated acquisition and learns their
near-infrared appearance through CycleBridge.

\subsection{Image Annotations}
\label{sec:supp_annotations}
VeinPose3D provides geometric annotations together with
the generated images, as visualized in
Fig.~\ref{fig:supp_annotations}. Finger contours, rotated
ROI boxes, projected keypoints, vein patterns, and joint-region cues are
derived from the corresponding 3D acquisition. As the
acquisition pose changes, the ROI orientation and landmark
positions follow the projected finger geometry, while the
joint-region cues locate the PIP and DIP neighborhoods.
These annotations provide supervision for downstream finger vein tasks, including ROI localization, landmark-based alignment, and vein pattern segmentation.

\subsection{Longitudinal Rotation Results}
\label{sec:supp_rotation_values}
The per-angle results in Tab~\ref{tab:supp_rotation_values}
complement the rotation curves in the main paper. With
\(1{,}000\) identities and 10 images per identity, VeinPose3D
outperforms Real only and FVeinSyn throughout the
\(-30^\circ\) to \(+30^\circ\) range. Increasing the number of
images per identity to 100 improves performance at all
19 angles, with larger gains at moderate rotations than
near the frontal view.

\section{Code and Data Availability}
\label{sec:supp_implementation}

The code and synthetic datasets will be publicly released
along with a project website upon publication.

\end{document}